\documentclass[]{fairmeta}
\usepackage{amsthm,amsmath,amssymb}
\usepackage{graphicx}
\usepackage{natbib}
\usepackage{subcaption}
\usepackage{algorithm,algorithmicx,algpseudocode}
\usepackage{multirow}
\usepackage{booktabs}
\usepackage[table]{xcolor}

\newtheorem{theorem}{Theorem}[]

\newtheorem{remark1}[theorem]{Remark}

\title{StyleSlot: Temporal Slot Separation and Scheduled Anti-CFG Distillation for Style Transfer}
\author{Enzo J. Vega, Rafael H. Carlos, Diego R. Espadero }
\affiliation{University of Salamanca}

 \correspondence{Diego R.  Espadero
  \email{dr.espadero@usal.es}}

\begin{document}

\abstract{
Minimax H3 is a 33B-parameter video generation model that can also synthesize still images through lightweight, training-free modifications, distinct from the dedicated Minimax H3-Image release. However, unmodified H3 video models fail to conduct content-preserving style transfer on either video or images. In this report, we present \textbf{StyleSlot}, a content-preserving image style transfer model built on the 33B Minimax H3 Video FL2VA backbone that also supports multi-subject-driven image generation. We separate content reference, style reference, and target image along the temporal axis of 3D RoPE using frame indices, pair asymmetric reference resolution preprocessing with decoupled content/style conditioning, and fine-tune the model using a noise-level-aware \emph{Anti-CFG-Distillation} objective anchored to a frozen unconditional teacher across a three-stage Curriculum Continual Learning schedule. We further detail an evaluation protocol combining qualitative comparisons with CSD style similarity, Content Preservation Cut-Off (CPC) scores, Aesthetic scores, and targeted ablations.
}

\maketitle

\section{Introduction}
Minimax H3 \citep{h3} is a state-of-the-art video generation model. Prior to the release of Minimax H3-Image \citep{h3image} for dedicated still-image synthesis, the open-source community noticed that H3 video checkpoints could also be applied to image generation through simple training-free modifications. Yet unmodified H3 video models do not work on content-preserving style transfer \citep{gatys2016image,telestyle,telestylev2,gatys2016preserving,promptroute} when given separate content and style reference images.

In this technical report, we first explain how to adapt the 33B H3 FL2VA video model into a dual-reference image generator. We then combine H3-specific training fixes \citep{h3} with curriculum \citep{bengio2009curriculum} and preprocessing principles from QwenStyle \citep{qwenstyle}: (1) a timestep-scheduled, frozen-teacher Anti-CFG-Distillation loss that prevents color bleaching and guidance drift on CFG-distilled flow models; (2) decoupled content and style conditioning via asymmetric reference resolutions, per-slot attention scaling, and temporal 3D RoPE index separation; (3) a three-stage Curriculum Continual Learning schedule balancing clean CDST triplets with reverse-synthesized in-the-wild style data; and (4) a style-gated evaluation suite using CSD, Content Preservation Cut-Off (CPC), and Aesthetic scores alongside qualitative comparisons. Please note that StyleSlot is trained strictly on H3 FL2VA rather than H3-Image \citep{h3image}, and the LoRA weights do not transfer to H3-Image. 

\begin{figure}[!ht]
    \centering
    \includegraphics[width=0.9\linewidth]{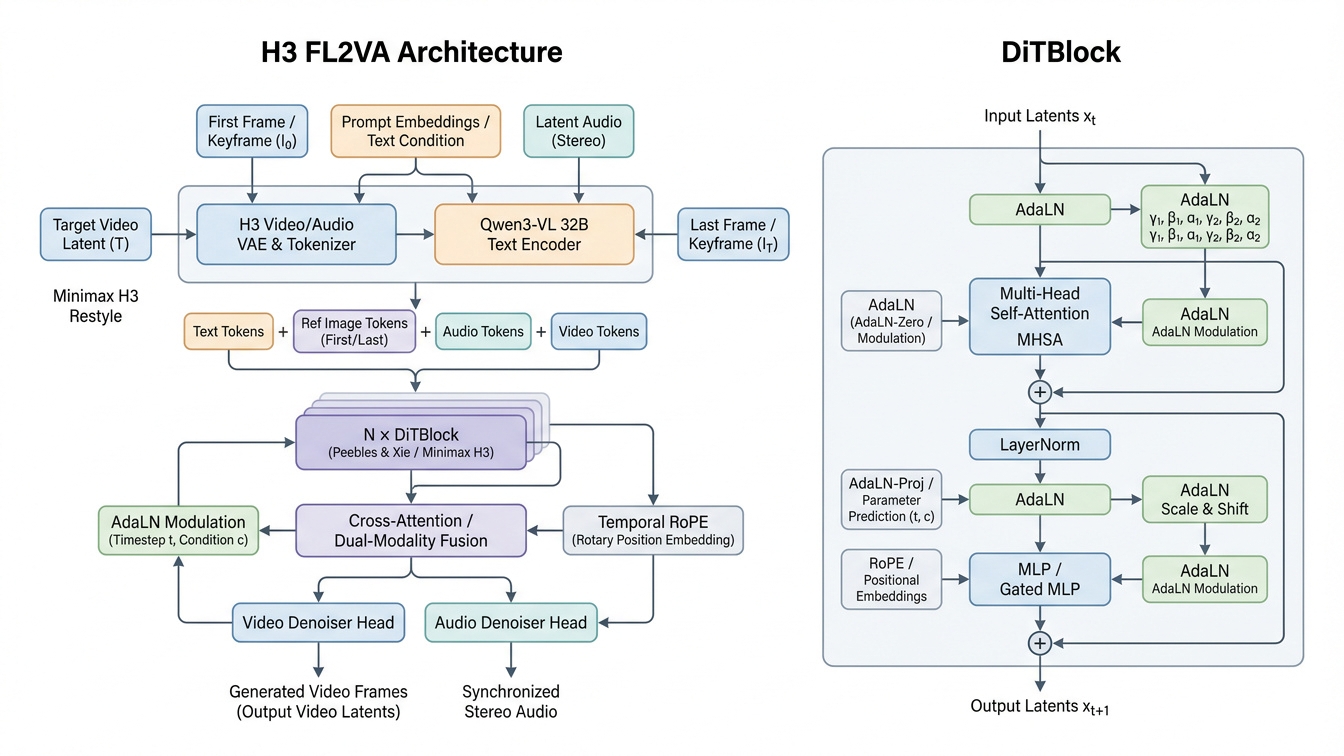}
    \captionsetup{type=figure}
    \captionof{figure}{The structure of H3 FL2VA and DiT Block (50 blocks total). We adapt FL2VA to an image generator given a single-frame video target, with matching colors in the DiT Block representing the same modality of AdaLN.}
    \label{figure_h3}
\end{figure}

\section{Related Work}
Modern generative modeling progressed from denoising diffusion probabilistic models \citep{ddpm}, latent diffusion models \citep{Rombach2021HighResolutionIS}, and SDXL \citep{podell2023sdxl} toward Diffusion Transformers (DiT) \citep{dit} and rectified flow  \citep{flowmatching,rectifiedflow,esser2024scaling}. Image generation and editing models \citep{flux2024,fastimagic,flux-2-2025,zhang2024hyper,zhang2023forgedit,h3,h3image,gpt4o,styleccl,song2020score,tan2024ominicontrol,,h3restyle,gpt5,zhang2024vp,zhang2025easycontrol}. Organizing reference and target frames along a shared temporal axis also connects to broader spatiotemporal video understanding and generation\citep{zhangv4d,he2016deep,zhang2022tfcnet,h3,huang20204d,dosovitskiy2020image,zhang2020knowledge},

\section{Methods}

\subsection{H3 Video Adaptation and Decoupled Reference Conditioning}
As shown in Figure~\ref{figure_h3}, we convert H3 FL2VA into a dual-reference image generator. The text prompt, content reference (first frame slot), and style reference (last frame slot) are fed to Qwen3-VL-32B \citep{bai2025qwen3}, and the extracted embeddings are mapped by an MLP and token refiner. In parallel, the content and style references are encoded by the H3 video VAE \citep{vae} to serve as visual conditions, while no audio is input to the model. The target is a one-frame video latent, duplicated to a two-frame sequence during VAE decoding because single-frame decoding can appear blurry; the duplicate frame is dropped after decoding.

Inside each of the 50 DiT blocks \citep{dit,flux2024,esser2024scaling,vaswani2017attention}, H3 uses modality-aware timestep embeddings projected through AdaLN \citep{adaln}, assigning distinct MLP parameters to text tokens, visual conditions/target, and audio. Visual conditions and target share the visual AdaLN MLP parameters with separate timesteps. We introduce three structural refinements so the backbone separates geometry from appearance rather than acting as a multi-subject composer:
\begin{itemize}
    \item \textbf{Temporal 3D RoPE separation with jitter:} We center the frame indices for the temporal dimension of 3D RoPE \citep{rope} at $(0, 48, 24)$ for content reference, style reference, and target image. During training, we apply small random offsets around the style slot index so the LoRA learns functional roles rather than overfitting to a single fixed coordinate triple, enabling multi-style composition at inference time.
    \item \textbf{Asymmetric reference resolution:} Following QwenStyle \citep{qwenstyle}, we keep the content reference at the exact target resolution $(H, W)$ (with $\min(H, W) = 1024$, stepping down to $832$ on 70\,GB GPUs) to preserve 1-to-1 spatial alignment between RoPE slot $0$ and target slot $24$. Conversely, we resize and crop the style reference to a square of side $\min(H, W)$, breaking aspect-ratio alignment with the target so slot $48$ transfers brushwork and color statistics instead of competing as a layout anchor.
    \item \textbf{Asymmetric slot gating and style timestep offset:} Because content and style share the visual AdaLN branch, we keep the content condition timestep fixed at $0$ for crisp edge preservation while testing a small nonzero timestep offset $t_{\mathrm{style}} \in [0, 0.1]$ on style tokens to soften subject geometry inside the style image. Cross-token attention weights $(\alpha_{\mathrm{content}}, \alpha_{\mathrm{style}})$ from target tokens to slots $0$ and $48$ allow continuous inference-time control over content fidelity versus stylization strength.
\end{itemize}

\subsection{Timestep-Scheduled Anti-CFG-Distillation Loss}
H3 FL2VA is a CFG-distilled model whose classifier-free guidance scale \citep{Ho2022ClassifierFreeDG,ddpm} is fixed to $1.0$ during inference. Because distillation hides the teacher guidance factor inside the weights, naive SFT degrades image quality and bleaches color.

In $v$-prediction rectified flow matching \citep{flowmatching,rectifiedflow}, the base Anti-CFG-Distillation loss re-injects guidance into the velocity target:
\begin{align}
    v_{\mathrm{target}} &= \frac{d\big((1 - t)x_0 + t\epsilon\big)}{dt} = \epsilon - x_0, \\
    v_{\mathrm{distill}} &= v_{\mathrm{uncond}}^{\mathrm{base}} + w(t)\,\big(v_{\mathrm{target}} - v_{\mathrm{uncond}}^{\mathrm{base}}\big), \\
    \mathcal{L}_{\mathrm{anti\text{-}CFG\text{-}distill}} &= \left\| v_{\mathrm{distill}} - v_{\mathrm{pred}} \right\|_2^2.
\end{align}
Two refinements stabilize optimization across training stages:
\begin{enumerate}
    \item \textbf{Frozen-teacher unconditional baseline:} Instead of evaluating $v_{\mathrm{uncond}}$ with the evolving LoRA weights, we compute $v_{\mathrm{uncond}}^{\mathrm{base}}$ under stop-gradient using the frozen base FL2VA checkpoint with dropped style and text conditions, preventing the effective guidance scale from drifting during continual training.
    \item \textbf{Noise-level-aware guidance schedule $w(t)$:} Centered on the community-estimated FL2VA guidance scale $w_0 = 4.0$, we apply a lower guidance weight near $t \to 1$ to lock global pose and silhouette from the content reference, ramping toward $w_0 = 4.0$ at mid-to-low noise ($t \in [0.2, 0.7]$) where palette, stroke texture, and contrast form.
\end{enumerate}

To curb composition copying and identity leakage when either reference contains prominent subjects or prior stylization \citep{zhang2025cdst}, we optionally add a lightweight frequency-split auxiliary term on the implied clean latent $\hat{x}_0 = x_t - t\,v_{\mathrm{pred}}$, pairing low-pass structural consistency against the content latent with mid/high-frequency feature statistics matching against the style latent.

\subsection{Three-Stage Curriculum Continual Learning}
\begin{enumerate}
    \item \textbf{Stage 1 (Style activation, $D_{\mathrm{collected}} \rightarrow M_1$):} Train a rank-32 LoRA \citep{lora} on clean curated triplets ($\sim$300K pairs across $\sim$30 style categories) so FL2VA learns clean restylization without color bleaching.
    \item \textbf{Stage 2 (Content locking, $D_2 \rightarrow M_2$):} Filter the clean pool to high content-similarity pairs ($D_2$), including stylized-content pairs and hard negatives where the style reference contains human faces or animals, and continue training with reduced high-noise guidance to lock geometry and suppress subject pasting.
    \item \textbf{Stage 3 (In-the-wild generalization, $D_3 \rightarrow M_3$):} Mix $D_2$ with a low ratio of reverse-synthesized in-the-wild triplets ($D_{\mathrm{synthetic}}$, drawn from a $\sim$1M pool) to broaden artistic media coverage without eroding Stage~2 layout fidelity.
\end{enumerate}
All stages use 8-bit AdamW \citep{adam,adamw} with learning rate $1 \times 10^{-4}$, \texttt{bf16} mixed precision \citep{bf16}, gradient checkpointing \citep{griewank2000algorithm}, and blockwise CPU offloading. Because inference runs with $\mathrm{CFG} = 1.0$, the resulting LoRA also composes cleanly with few-step schedule distillation without dual-branch guidance overhead.

\begin{table}[!ht]
    \centering
    \caption{Three-stage Curriculum Continual Learning recipe combining CDST triplets with QwenStyle data curation and H3 FL2VA optimization settings.}
    \label{tab_curriculum}
    \begin{tabular}{llll}
        \toprule
        \textbf{Stage} & \textbf{Data Pool} & \textbf{Primary Objective} & \textbf{Key Training Setting} \\
        \midrule
        Stage 1 ($M_1$) & $D_{\mathrm{collected}}$ ($\sim$300K clean) & Activate style transfer & Rank-32 LoRA, $w_0 = 4.0$, LR $1\text{e-}4$ \\
        Stage 2 ($M_2$) & $D_2$ (high content-sim + hard neg.) & Lock geometry \& pose & Lower high-$t$ $w(t)$, asymmetric crop \\
        Stage 3 ($M_3$) & $D_2$ + low-ratio $D_{\mathrm{synthetic}}$ ($\sim$1M pool) & Rare/in-the-wild styles & Frozen $v_{\mathrm{uncond}}^{\mathrm{base}}$, \texttt{bf16} + CPU offload \\
        \bottomrule
    \end{tabular}
\end{table}

\section{Experiments}

\subsection{Baselines and Prompting Protocol}
We compare StyleSlot (built on FL2VA) against TeleStyle V1 \citep{telestyle}, TeleStyle V2 \citep{telestylev2}, base H3 FL2VA \citep{h3}, and H3-Image \citep{h3image}. For H3-Image and H3 FL2VA, we use the prompt \texttt{"style transfer the style of <Picture 2> to <Picture 1>"}. For StyleSlot, TeleStyle V1, and TeleStyle V2, we use \texttt{"Style Transfer the style of Picture 2 to Picture 1, and keep the content and characteristics of Picture 1."}. For fair cross-backbone comparison, we also evaluate matched prompt templates across all models.

\subsection{Qualitative Comparison}
\begin{figure*}[t]
    \centering
    \includegraphics[width=1\linewidth]{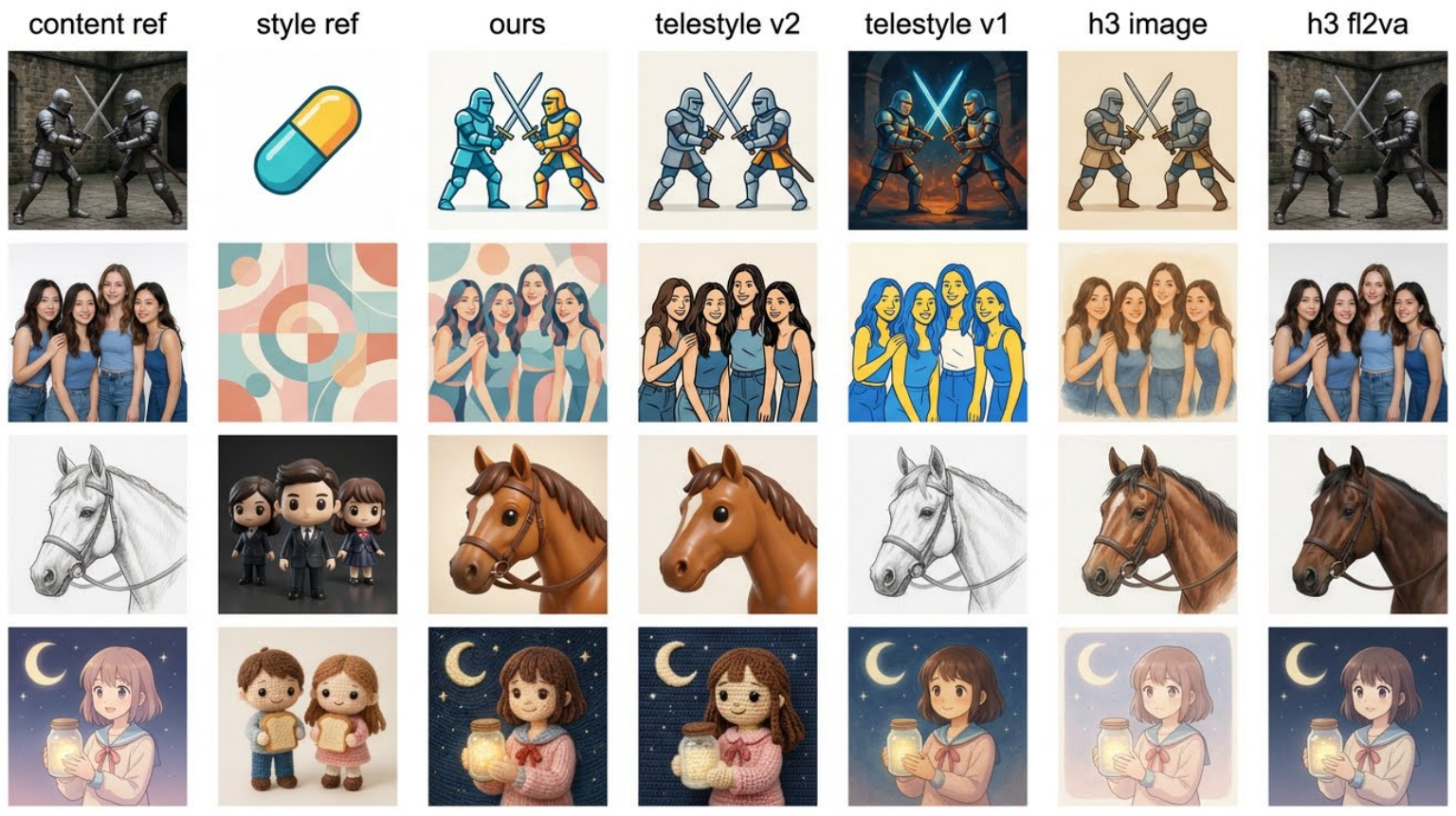}
    \vspace{-3cm}
    \caption{Comparing StyleSlot (ours), TeleStyle V1 and V2, H3 Image, and H3 FL2VA.}
    
    \label{figure_cmp}
\end{figure*}

Figure~\ref{figure_cmp} shows qualitative results across photorealistic and stylized content references. StyleSlot and TeleStyle V2 consistently outperform the remaining baselines:
\begin{itemize}
    \item \textbf{TeleStyle V1} performs well when the content reference is photorealistic, yet becomes unstable when the content reference is already stylized.
    \item \textbf{H3-Image} behaves as a model biased toward multi-subject composition, combining subjects from the content and style references instead of restyling the content reference.
    \item \textbf{Base H3 FL2VA} cannot conduct content-preserving style transfer without task-specific fine-tuning.
\end{itemize}
Beyond style transfer, StyleSlot retains the capability to perform multi-subject image customization tasks.

\subsection{Quantitative Evaluation and Ablation Design}
To complement Figure~\ref{figure_cmp} without rewarding trivial content copying, we adopt the QwenStyle metric suite \citep{qwenstyle} alongside targeted ablations (Table \ref{tab_ablation}):
\begin{itemize}
    \item \textbf{CSD Score:} \citep{csd} Measures style representation similarity between the generated output and the style reference.
    \item \textbf{CPC Score (@0.5 and @0.3:0.9):} \citep{telestyle} Content Preservation Cut-Off score, which gates content similarity on meeting a minimum style-transfer threshold so models cannot game content metrics by ignoring the style reference.
    \item \textbf{Aesthetic Score:} \citep{schuhmann2022laion,schuhmann2022improved} Tracks visual quality and detects contrast collapse or color bleaching across guidance scales.
\end{itemize}

\begin{table}[!ht]
    \centering 
    \begin{tabular}{lcccc}
        \toprule
        \textbf{Variant / Baseline} & \textbf{CSD $\uparrow$} & \textbf{CPC@0.5 $\uparrow$} & \textbf{CPC@0.3:0.9 $\uparrow$} & \textbf{Aesthetic $\uparrow$} \\
        \midrule
        H3 FL2VA (base) & 0.429 & 0.271 & 0.199 & 6.136 \\
        H3-Image (base) & 0.496 & 0.341 & 0.170 & 6.233 \\
        TeleStyle V1 \citep{telestyle} & 0.577 & 0.441 & 0.304 & 6.317 \\
        TeleStyle V2 \citep{telestylev2} & 0.660 & \underline{0.556} & 0.390 & \underline{6.404} \\
        \midrule
        StyleSlot ($w = 4.0$, constant, Stage 1) & 0.567 & 0.459 & 0.273 & 6.293 \\
        + Frozen $v_{\mathrm{uncond}}^{\mathrm{base}}$ \& scheduled $w(t)$ & 0.628 & 0.508 & 0.353 & 6.357 \\
        + Square style crop \& RoPE jitter & \underline{0.696} & 0.504 & \underline{0.416} & 6.394 \\
        + Stages 2--3 curriculum ($M_3$, full) & \textbf{0.699} & \textbf{0.560} & \textbf{0.439} & \textbf{6.492} \\
        \bottomrule
    \end{tabular}
    \caption{Comparison against the TeleStyle series.}
\end{table}
    \label{tab_ablation}

\subsection{Extension to Native Multi-Frame Video Restyling}
To eliminate single-frame duplication during VAE decoding, the same curriculum extends to short $N$-frame clips ($N \in \{8, 16\}$) by placing content frames on contiguous temporal RoPE indices starting at $0$, anchoring the square-cropped style reference outside the clip window (e.g., index $48$ or $64$), and aligning target frames with the content indices.

\section{Conclusion}
We presented the framework for StyleSlot, the  content-preserving  restylization model built on the 33B Minimax H3 Video FL2VA backbone. Combining temporal 3D RoPE separation, asymmetric QwenStyle reference preprocessing, frozen-teacher scheduled Anti-CFG-Distillation, and three-stage Curriculum  Learning prevents color bleaching and composer leakage while preserving multi-subject customization.

{
\bibliographystyle{ieee}
\bibliography{paper}
}
\end{document}